\documentclass[10pt,twocolumn,letterpaper]{article}

\usepackage{cvpr}              

\usepackage{multirow}

\definecolor{cvprblue}{rgb}{0.21,0.49,0.74}
\usepackage[pagebackref,breaklinks,colorlinks,allcolors=cvprblue]{hyperref}

\def\confName{CVPR}
\def\confYear{2027}

\title{DyNeCo: Dynamics-Guided Predictive Compression of Neural Population Activity}

\author{
Yik San Cheng \quad Runkai Zhao$^{*}$ \quad Weidong Cai$^{*}$ \\
The University of Sydney \\
{\tt\small yiksan.cheng@sydney.edu.au \quad runkai.zhao@sydney.edu.au \quad tom.cai@sydney.edu.au}
} 

\begin{document}
\maketitle
\renewcommand{\thefootnote}{}
\footnotetext{* Corresponding authors.}
\renewcommand{\thefootnote}{\arabic{footnote}}
\begin{abstract}

Large-scale calcium imaging reveals the evolving
activity of distributed neural populations, 
yet the resulting high-dimensional recordings are costly to store and model.
Under severe compression, the challenge is not simply to preserve prominent
or predictable fluorescence patterns, 
but to retain the information needed to characterize how
neural populations evolve.
Neural dynamics reflect both field-specific
activity and coordinated interactions across
distributed populations, where dominant local
patterns are not necessarily the most informative
for predicting population evolution.
We therefore posit that learning how neural states
evolve across populations can guide what information
survives compression.
To this end, we propose a two-stage framework for
dynamics-guided predictive neural compression.
First, we integrate binary spherical quantization
(BSQ) into joint-embedding predictive learning
to obtain compact discrete neural representations.
We then introduce a structured neural dynamics model
that captures field-local spatiotemporal evolution,
exchanges predictive summaries across imaging fields,
and incorporates visual and behavioral conditions.
Crucially, rather than treating the compressed
representations as fixed, we jointly fine-tune
the encoder through future-state prediction,
allowing neural dynamics to guide information
preservation within a limited bit budget.
Experiments on the MICrONS functional imaging
dataset of mouse visual cortex show average relative
improvements of 1.41\%, 1.15\%, and 3.62\%
in pupil decoding, visual stimulus classification,
and neural population activity decoding,
respectively, compared with predictive compression
without dynamics guidance at matched
compression ratios of 32--256$\times$.
These results suggest that modeling neural state
evolution can improve the information preserved
by compact neural representations.



\end{abstract}    
\begin{figure}[t]
    \centering
    \includegraphics[width=\columnwidth]{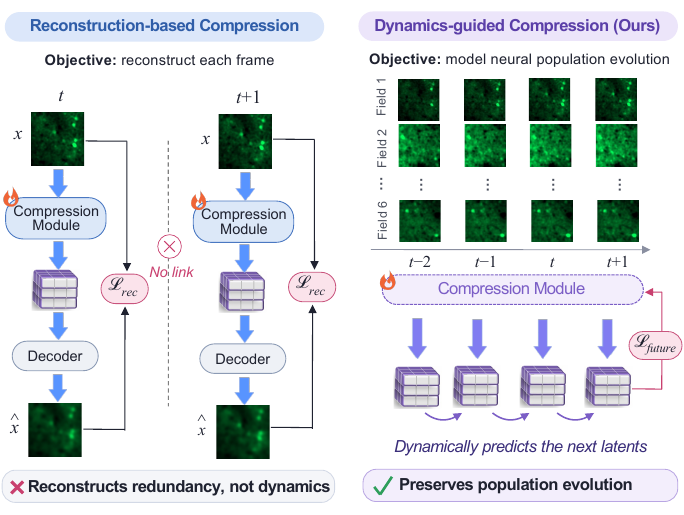}
    \vspace{-6pt}
    \caption{
    Large-scale calcium imaging contains
    high-dimensional, spatially distributed,
    and temporally evolving neural activity
    with substantial spatiotemporal redundancy.
    Unlike reconstruction-based compression,
    which prioritizes observation fidelity,
    our approach leverages neural population
    dynamics to guide encoder refinement,
    encouraging compact representations
    that retain evolution-relevant information.
    }
    \label{fig:teaser}
    \vspace{-20pt}
\end{figure}

\vspace{-20pt}
\section{Introduction}
\label{sec:introduction}

Neural computation is fundamentally dynamical.
Information is expressed not only in the activity
of individual neurons, but also in how coordinated
population states evolve over time
\cite{horrocks2024flexible,manley2024million,
gosztolai2025marble,dahmen2026strong}.
Recent advances in large-scale two-photon calcium
imaging have made it possible to observe these
dynamics across distributed neural populations\cite{manley2024million,microns2025functional}.
For instance, the MICrONS functional connectomics
dataset captures activity from tens of thousands
of neurons across multiple areas of the mouse
visual cortex \cite{microns2025functional,Ding2025FunctionalWiring}.
However, such recordings produce massive,
high-dimensional fluorescence observations
containing substantial spatiotemporal redundancy
and measurement variability.
Storing and modeling these observations at their
native resolution is computationally demanding,
raising a fundamental question: how can neural
activity be aggressively compressed without
discarding the information needed to characterize
its evolution?

Learning compact representations offers a
promising solution, yet {what should be
preserved under a limited bit budget} remains
a critical question
\cite{ge2024task,gadot2025rl,
huang2026discovering}.
Conventional reconstruction-oriented compression,
including autoencoder-based approaches
\cite{vanDenOord2017vqvae,esser2021vqgan,
jia2024glc,kim2024c3}, primarily optimizes
the fidelity of observed signals, 
potentially allocating representation capacity to redundant
or measurement-specific variations.
However, faithfully representing fluorescence
observations does not necessarily preserve the
information most relevant to future neural activity.
This suggests that effective neural compression
should be guided not only by observation fidelity,
but also by the dynamical relevance of the
information being retained.
Predictive self-supervised learning offers an
alternative by exploiting contextual regularities
to predict latent features rather than reconstruct
raw observations \cite{assran2023ijepa,bardes2024vjepa,
assran2025vjepa2,mur2026vjepa21,baevski2022data2vec}.
This is particularly appealing for calcium imaging,
where spatial and temporal dependencies provide
rich predictive context without requiring every
fluorescence variation to be reproduced.
However, predictive learning in continuous feature
spaces does not inherently constrain representation
capacity, 
while post-hoc quantization does not allow the
predictive objective to directly shape the
information retained by the discrete codes.
This motivates integrating quantization compression into
predictive learning itself, allowing limited
representation capacity to be allocated according
to informative spatiotemporal structure.

{However, {contextual predictability and
dynamical relevance are not equivalent}.
Masked feature prediction encourages the model
to capture information that can be inferred from
spatial and temporal context, but does
not explicitly require the resulting representation
to preserve the distinctions between neural states
that matter for their evolution.}
In particular, neural states with similar observed
patterns may carry different implications for
their evolution,
while prominent observation-level variations may
contribute little to predicting future population
states.
From a dynamical systems perspective, a neural
state is informative not only through its observed
activity pattern, but also through its relationship
to future state transitions
\cite{pandarinath2018lfads,
gosztolai2025marble,sani2024dissociative,
wang2024exploring,wakhloo2026neural}.
This suggests a complementary principle for neural
compression: learning how neural states evolve can
provide an additional signal for determining
which information should survive a limited
discrete bottleneck.

Importantly, information relevant to neural
population evolution may extend beyond
locally prominent activity patterns.
Distinct neural populations exhibit
field-specific dynamics while participating
in coordinated interactions across distributed
populations.
Studies of inter-areal communication have
shown that dominant activity patterns within
one population are not necessarily those most
informative about another, with predictive
interactions concentrated in selective
low-dimensional subspaces
\cite{semedo2019cortical,ruff2026information}.
Under constrained representation capacity,
such distributed predictive information may
compete with locally prominent activity.
Moreover, neural dynamics reflect the interplay
between intrinsic activity and external sensory
and behavioral influences\cite{horrocks2024flexible,
Wang2025NeuralFoundation,wang2026neuronal}.
These observations suggest that information
preservation should be informed by
\emph{conditional population dynamics},
accounting for both field-specific evolution
and predictive dependencies across distributed
populations under shared external conditions. 
Such structured dynamics can provide a
complementary learning signal for refining
what neural compression preserves. 

\begin{figure*}[t]
    \centering
    \includegraphics[width=\textwidth]{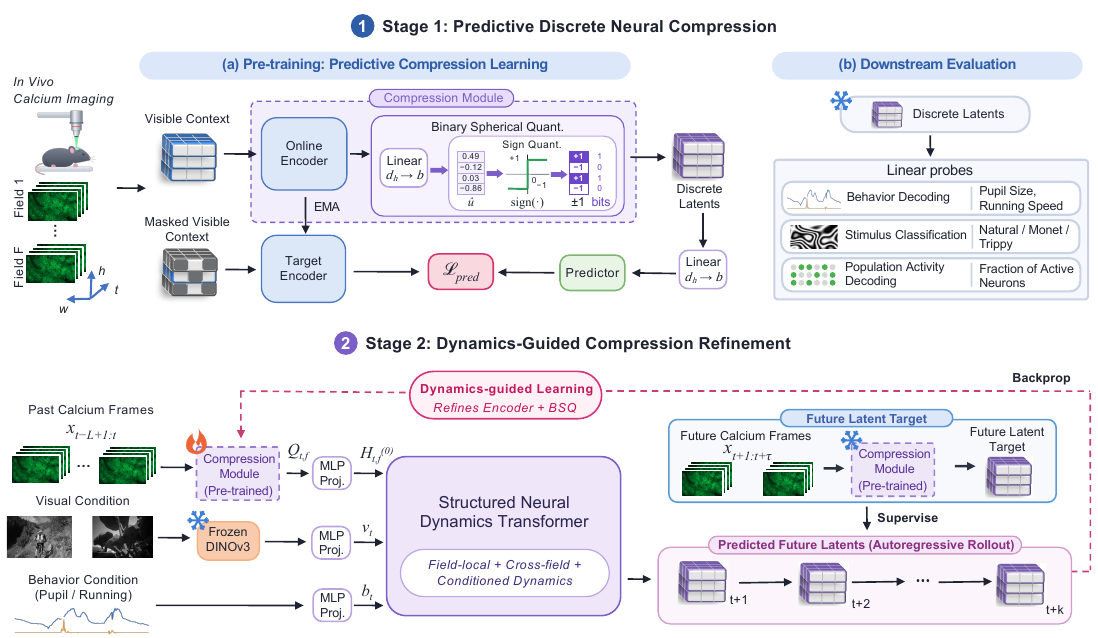}
    \vspace{-6pt}
    \caption{
    \textbf{Overview of the proposed two-stage framework.}
    \textbf{Stage 1: Predictive Discrete Neural Compression}
    learns compact, observation-grounded discrete representations of
    calcium imaging through joint-embedding
    predictive learning with binary spherical
    quantization.
    Compressed representations are evaluated
    through downstream linear probes for
    behavior decoding, stimulus classification,
    and population activity decoding.
    \textbf{Stage 2: Dynamics-Guided Compression Refinement}
    models conditional neural population evolution
    with a structured neural dynamics Transformer
    with field-local spatiotemporal modeling,
    summary-based cross-field interactions,
    and visual-behavioral conditioning.
    Future latent prediction is supervised by
    fixed targets from the pretrained Stage~1
    compression module, and the prediction loss is backpropagated to refine the compression module within the same bit budget.
    }
    \label{fig:framework}
    \vspace{-13pt}
\end{figure*}

Motivated by these complementary principles,
we propose a two-stage framework for
\emph{dynamics-guided predictive neural compression},
as illustrated in Fig.~\ref{fig:framework}.
Because calcium fluorescence is a noisy, indicator-filtered observation of neural activity, whose most predictable temporal components (baseline drift, indicator decay) are not neural dynamics, we first learn an observation-grounded state representation before using future-state prediction to refine it.
In Stage~1, we integrate binary spherical
quantization (BSQ)~\cite{zhao2025bsq} directly into joint-embedding
predictive self-supervision, learning compact
discrete neural representations through a
rate-constrained predictive objective.
The discrete bottleneck lies within the prediction pathway,
allowing predictive learning to shape information
preservation under a fixed bit budget.
Stage 1 is a prerequisite rather than a warm-up: it defines the observation-grounded discrete code space whose frozen codes serve as future-state targets in Stage 2, preventing the trivial solution in which the encoder collapses to temporally predictable but uninformative codes.
In Stage~2, we introduce a structured neural
dynamics model combining field-local
spatial and causal temporal attention,
summary-based cross-field attention, and
visual-behavioral conditioning.
Rather than treating the compressed representations
as fixed, we jointly optimize the dynamics model
and compression encoder through future-state
prediction, allowing structured neural dynamics
to refine the information retained by the
discrete bottleneck.
The resulting encoder can independently produce
compact neural representations at evaluation.

\begin{itemize}
    
    \item We propose DyNeCo, a two-stage dynamics-guided neural compression framework that first learns observation-grounded discrete representations via predictive self-supervision, then refines the compression encoder through future-state prediction, so that neural population dynamics determine what information survives a fixed bit budget.

    \item We develop a structured dynamics model that correlates field-local evolution with cross-population interactions under visual-behavioral conditions, refining the compression encoder via future-state prediction.

    \item Extensive experiments on MICrONS
    demonstrate improvements ofof 1.41\%, 1.15\%,
    and 3.62\% in behavioral, sensory, and neural
    population activity readouts, respectively,
    at matched compression rates of
    32--256$\times$.

\end{itemize}


\section{Related Work}
\label{sec:related}

\paragraph{Predictive representation learning and compression.}
Self-supervised representation learning has
explored predictive objectives beyond pixel reconstruction
\cite{baevski2022data2vec,grill2020bootstrap,
chen2026vl,dong2024brain}.
I-JEPA~\cite{assran2023ijepa} and V-JEPA
models~\cite{bardes2024vjepa,assran2025vjepa2,
mur2026vjepa21}
learn visual representations through latent
feature prediction, capturing spatial and
temporal structure without reconstructing
raw observations.
Latent-space world models
explore future-state prediction over
visual representations
\cite{zhou2411dino,huang2026vjepa}.
In parallel, discrete representation learning
has advanced through VQ-VAE~\cite{vanDenOord2017vqvae},
VQGAN~\cite{esser2021vqgan}, and binary spherical
quantization (BSQ)~\cite{zhao2025bsq},
alongside efficient visual tokenization
methods~\cite{yu2024magvit2,yu2024titok}.
Recent work has extended latent
compression to high-dimensional scientific
data~\cite{zhao2026wla,aeolus2025vaeformer,
nishimura2024braincodec}.
Studies of predictive information under
biological compression highlight
the importance of preserving information
relevant to future states rather than
observations alone~\cite{durian2026predictive}.
While these advances demonstrate the
benefits of predictive learning and compact
representations
\cite{ge2024task,gadot2025rl,
park2025test,huang2026discovering},
learning contextual structure
does not explicitly ensure that information
relevant to future neural evolution is
retained under a constrained bit budget.
We therefore combine predictive discrete
compression with dynamics-guided refinement,
using future-state prediction t
shape the information 
preserved by the compression encoder.

\vspace{0.5em}
\noindent
\textbf{Neural population dynamics modeling.}
Neural population activity often exhibits
coordinated, low-dimensional structure
\cite{manley2024million,horrocks2024flexible,
gosztolai2025marble,dahmen2026strong,
wakhloo2026neural},
motivating latent dynamics modeling through
LFADS~\cite{pandarinath2018lfads}
and geometric representation learning through
MARBLE~\cite{gosztolai2025marble}.
Studies of inter-areal communication further
reveal that predictive interactions between
populations can be concentrated in selective
communication subspaces
\cite{semedo2019cortical}.
Recent learning-based methods have advanced
population-level representation learning
and neural forecasting
\cite{schneider2023learnable,
azabou2023unified,ye2023neural,
wang2024exploring,yin2026brainvista,
antoniades2024neuroformer,
yang2025hierarchical}, including
Population Transformer~\cite{chau2025population},
POCO~\cite{duan2025poco}, and
CalM~\cite{xu2026calm}.
Related neural foundation models further
explore transferable representations across
neurons, sessions, and brain regions
\cite{zhang2024universal,arora2026know,
ortega2024brainlm,dong2026brain,
zhengneuroclus,hosseini2026cross,
bae2026neural}.
Meanwhile, neural response models incorporating
visual stimuli and latent population factors
highlight the importance of external context
and intrinsic neural states
\cite{Wang2025NeuralFoundation,
schmidt2025dynamic,bae2026decoding,
wang2026neuronal}.
Although these approaches advance the learning
and prediction of neural population dynamics,
they primarily investigate neural representations
or forecasting performance rather than
dynamics-guided refinement of a rate-constrained
calcium imaging compressor.
Our framework instead uses conditional
future-state prediction to jointly refine
the compression encoder and dynamics model,
enabling neural population evolution to
guide information preservation under
constrained bit budgets.

\section{Method}
\label{sec:method}

We posit that effective high-ratio neural compression requires two complementary constraints, applied in sequence: grounding the representation in neural observations, and refining it toward the temporal evolution of distributed neural populations. Calcium fluorescence is a noisy, indicator-filtered observation of neural activity, and its most predictable temporal components, such as baseline drift and indicator decay, do not reflect neural dynamics. A compact state representation must therefore first be estimated from the observations before its evolution can serve as a learning signal. We obtain this representation through predictive self-supervision, which exploits the spatiotemporal regularities of calcium imaging, while a discrete bottleneck limits the information retained under a constrained bit budget. However, contextual feature prediction alone does not explicitly preserve information relevant to future population transitions, particularly transitions involving predictive dependencies across distributed populations. We therefore propose a two-stage framework for dynamics-guided predictive neural compression (Fig.~\ref{fig:framework}). In Stage 1, we integrate binary spherical quantization into predictive self-supervised learning to establish an observation-grounded discrete state space (Sec.~\ref{sec:representation}). 
In Stage 2, we introduce a structured neural dynamics model that captures field-local spatiotemporal evolution and cross-field interactions under visual and behavioral conditioning (Sec.~\ref{sec:dynamics}). Its future-state prediction, supervised by fixed Stage 1 codes, jointly refines the dynamics model and the compression encoder, allowing neural population dynamics to reshape information allocation within the same bit budget (Sec.~\ref{sec:refinement}).

\subsection{Predictive Discrete Neural Compression}
\label{sec:representation}

Calcium imaging captures neural activity through
high-dimensional fluorescence observations with
substantial spatiotemporal redundancy and
measurement variability.
Effective compression should therefore prioritize
informative activity patterns rather than equally treating
all observation-level variations.
Predictive self-supervision offers a way to learn
such structure by exploiting contextual regularities
without reconstructing raw observations.
Coupling it with a discrete bottleneck allows
predictive supervision to shape which information
survives a limited bit budget. 

Specifically, we adopt a joint-embedding predictive learning
architecture \cite{bardes2024vjepa,mur2026vjepa21}
and integrate binary spherical quantization
(BSQ) into its predictive learning pathway.
A shared frame-causal online encoder $\mathcal{E}_{\theta}$ extracts
spatiotemporal features from calcium imaging
sequences across different fields, while an
exponential moving average (EMA) target encoder
$\mathcal{E}_{\bar{\theta}}$~\cite{grill2020bootstrap}
provides continuous targets for masked feature
prediction.
By placing BSQ between the online encoder and
predictor, the predictive objective must operate
through compact discrete latents.
This encourages the encoder to preserve
contextually informative neural activity
within the constrained representation capacity.
Formally, given an encoder feature
$\mathbf{h}_i\in\mathbb{R}^{d_h}$,
the BSQ module~\cite{zhao2025bsq} produces a $b$-bit discrete
representation:
\begin{equation}
\label{eq:bsq}
\begin{aligned}
\mathbf{u}_i &=
\frac{\mathbf{W}_{\mathrm{in}}\mathbf{h}_i+
\mathbf{b}_{\mathrm{in}}}
{\|\mathbf{W}_{\mathrm{in}}\mathbf{h}_i+
\mathbf{b}_{\mathrm{in}}\|_2},\\
\mathbf{q}_i &=
\operatorname{sign}(\mathbf{u}_i),\\
\overline{\mathbf{h}}_i &=
\mathbf{W}_{\mathrm{out}}
\frac{\mathbf{q}_i}{\sqrt{b}}
+\mathbf{b}_{\mathrm{out}},
\end{aligned}
\end{equation}
where $i$ indexes a spatiotemporal patch token,
$d_h$ denotes the encoder feature dimension,
and $b$ specifies the number of bits per token.
The learned projections
$\mathbf{W}_{\mathrm{in}}\in\mathbb{R}^{b\times d_h}$
and
$\mathbf{W}_{\mathrm{out}}\in\mathbb{R}^{d_h\times b}$,
with corresponding biases
$\mathbf{b}_{\mathrm{in}}\in\mathbb{R}^{b}$
and
$\mathbf{b}_{\mathrm{out}}\in\mathbb{R}^{d_h}$,
map features into and out of the binary latent space.
The normalized features
$\mathbf{u}_i\in\mathbb{R}^{b}$ are quantized into
the binary code
$\mathbf{q}_i\in\{-1,+1\}^{b}$, 
which are then mapped to the predictor feature space
as $\overline{\mathbf{h}}_i\in\mathbb{R}^{d_h}$. 
A straight-through estimator enables gradient
propagation through binary quantization.

The predictor receives only quantized context
features and predicts continuous target features
provided by the EMA encoder $\mathcal{E}_{\bar{\theta}}$.
Consequently, predictive supervision directly
constrains the information passing through the
discrete bottleneck.
The Stage~1 objective is:
\begin{equation}
\label{eq:stage1_loss}
\mathcal{L}_{\mathrm{S1}}
=
\mathcal{L}_{\mathrm{pred}}
+
\lambda_{\mathrm{BSQ}}\mathcal{L}_{\mathrm{BSQ}},
\end{equation}
where
$\mathcal{L}_{\mathrm{pred}}
=\mathcal{L}_{\mathrm{mask}}
+\lambda_{\mathrm{ctx}}\mathcal{L}_{\mathrm{ctx}}$
combines masked feature prediction with
distance-weighted context supervision.
$\mathcal{L}_{\mathrm{BSQ}}$ regularizes the
discrete bottleneck,
while
$\lambda_{\mathrm{ctx}}$ and
$\lambda_{\mathrm{BSQ}}$ control the respective
loss contributions. 

After predictive compression learning,
the online encoder $\mathcal{E}_{\theta}$ and BSQ module form the
compression module.
This establishes an observation-grounded
discrete representation space, which is
subsequently refined using the predictive
structure of neural population evolution
in Stage~2.

\subsection{Structured Neural Dynamics Learning}
\label{sec:dynamics}

Neural population dynamics exhibit a multiscale
organization: individual populations retain
field-specific activity patterns,
while their evolution is shaped by dependencies
across distributed populations.
Shared visual inputs and behavioral states
further modulate these coordinated dynamics
\cite{horrocks2024flexible,Wang2025NeuralFoundation,
bae2026decoding,wang2026neuronal}.
Motivated by this organization, we introduce
a Structured Neural Dynamics Transformer that
preserves field-local representations while
enabling summary-based cross-field attention
under visual-behavioral conditioning.

\vspace{0.5em}
\noindent
\textbf{Field-local spatiotemporal modeling.}
Given the discrete latents
$\mathbf{q}_{t,f,p}\in\{-1,+1\}^{b}$
from Sec.~\ref{sec:representation}, we embed
each neural patch into a $D$-dimensional
representation:
\begin{equation}
\label{eq:wm_embed}
\mathbf{h}_{t,f,p}^{(0)}
=
\mathbf{W}_{q}\mathbf{q}_{t,f,p}
+\mathbf{e}_{p}
+\mathbf{e}_{f}
+\mathbf{e}_{t},
\end{equation}
where $t$, $f$, and $p$ index time, imaging field,
and spatial patch.
$\mathbf{W}_{q}\in\mathbb{R}^{D\times b}$
is a learned projection, and
$\mathbf{e}_{p},\mathbf{e}_{f},\mathbf{e}_{t}
\in\mathbb{R}^{D}$ denote spatial, field,
and temporal embeddings.


To capture field-level context, we introduce
$K$ learnable summary tokens for each field.
These tokens attend to field-local neural patch
tokens through spatial self-attention,
progressively aggregating information
from spatially distributed activity patterns.
These summaries
learn compact representations of each field
through the predictive learning objective.
Visual stimuli are represented by mean-pooled
features from a frozen DINOv3 encoder~\cite{simeoni2025dinov3},
while behavioral measurements are embedded
using an MLP. Both modalities are projected
into the $D$-dimensional token space, yielding
$\mathbf{C}_{t}^{\mathrm{raw}}
\in\mathbb{R}^{C\times D}$, where $C$
denotes the number of condition tokens.
Together with field-specific copies of these
conditions, the summary and neural patch tokens
form the local sequence
$\mathbf{Z}_{t,f}^{(0)}
\in\mathbb{R}^{(P+K+C)\times D}$,
where $P$ is the number of patches per field.


To preserve field-specific activity while modeling
its temporal evolution, we factorize attention
into field-local spatial and causal temporal
operations~\cite{bertasius2021timesformer, liu2022video}:
\begin{align}
\label{eq:local_attn}
\overline{\mathbf{Z}}_{t,f}^{(\ell)}
&=
\mathcal{A}_{s}^{(\ell)}
\left(\mathbf{Z}_{t,f}^{(\ell-1)}\right),\\
\widetilde{\mathbf{Z}}_{:,f,j}^{(\ell)}
&=
\mathcal{A}_{t}^{(\ell)}
\left(\overline{\mathbf{Z}}_{:,f,j}^{(\ell)}\right),
\end{align}
where $\ell$ indexes the transformer block,
and $j\in\{1,\ldots,P+K+C\}$ indexes a token
position.
$\mathcal{A}_{s}$ performs spatial
self-attention independently within each field
and time step, while $\mathcal{A}_{t}$ applies
causal temporal attention along each
token trajectory.
This preserves spatially resolved neural
representations while allowing each time step
to integrate past neural activity without
accessing future neural states.

\begin{table*}[t]
\centering
\small
\renewcommand{\arraystretch}{1.2}
\setlength{\tabcolsep}{4pt}

\newcommand{\bestscore}[1]{%
  \textcolor{red!70!black}{\textbf{#1}}}
\newcommand{\secondscore}[1]{%
  \textcolor{blue!70!black}{\textbf{#1}}}

\caption{
\textbf{High-ratio neural compression and downstream
representation evaluation on MICrONS.}
DyNeCo$^\dagger$ denotes the variant
without dynamics-guided refinement,
while DyNeCo denotes the full model.
All downstream scores are multiplied by
$100$ for readability, with identical
evaluation protocols across methods.
Best and second-best results are highlighted in
\textcolor{red!70!black}{\textbf{red}} and
\textcolor{blue!70!black}{\textbf{blue}},
respectively.
}
\label{tab:compression}

\begin{tabular*}{\textwidth}{
@{\extracolsep{\fill}}lccccccc}
\toprule
\textbf{Method} &
\textbf{Bit} &
\textbf{BPP}$\downarrow$ &
\textbf{CR}$\uparrow$ &
\textbf{Pupil $R^2$}$\uparrow$ &
\textbf{Running $R^2$}$\uparrow$ &
\textbf{Frame macro-F1}$\uparrow$ &
\textbf{Population $R^2$}$\uparrow$ \\
\midrule

VQGAN~\cite{esser2021vqgan}
& -- & .039 & $\times$409.6
& 50.2 & -11.0 & 88.6 & 61.5 \\

VQ-VAE~\cite{vanDenOord2017vqvae}
& -- & .039 & $\times$409.6
& 49.5 & \bestscore{-3.2}
& 87.6 & 60.0 \\

VAEFormer~\cite{aeolus2025vaeformer}
& -- & .250 & $\times$64
& 53.8 & -5.8 & 89.9 & 56.8 \\

\midrule

\multirow{3}{*}{WLA~\cite{zhao2026wla}}
& 16 & .063 & $\times$256
& 47.6 & -22.9 & 81.9 & 60.7 \\

& 64 & .250 & $\times$64
& 46.5 & -13.5 & 79.3 & 60.1 \\

& 128 & .500 & $\times$32
& 43.9 & -21.0 & 75.0 & 59.3 \\

\midrule

\multirow{3}{*}{DyNeCo$^\dagger$}
& 16 & .063 & $\times$256
& 53.3 & \secondscore{-3.6}
& 89.0 & 62.0 \\

& 64 & .250 & $\times$64
& 54.9 & -7.5 & 89.9 & 63.1 \\

& 128 & .500 & $\times$32
& 54.5 & -9.0 & 90.1 & 62.5 \\

\midrule

\multirow{3}{*}{DyNeCo}
& 16 & .063 & $\times$256
& 54.0 & \bestscore{-3.2}
& 90.2 & 63.4 \\

& 64 & .250 & $\times$64
& \bestscore{55.7} & -6.7
& \secondscore{90.8}
& \bestscore{65.7} \\

& 128 & .500 & $\times$32
& \secondscore{55.3} & -7.4
& \bestscore{91.1}
& \secondscore{65.3} \\

\bottomrule
\end{tabular*}
\vspace{-10pt}
\end{table*}

\vspace{0.5em}
\noindent
\textbf{Summary-based cross-field attention.}
The dominant activity patterns
within a population need not be those most
informative for predicting activity in other populations~\cite{semedo2019cortical}.
Under a constrained bit budget, preserving
information relevant to distributed population
evolution therefore require looking beyond
locally prominent activity patterns. 
To model such cross-population predictive dependencies,
we use the learned field summaries as a compact
interface for cross-field communication.
After field-local attention, each field
provides $K$ summary tokens that aggregate
information from its spatially distributed
neural patches.


Let $\widetilde{\mathbf{S}}_{t,f}^{(\ell)}
\in\mathbb{R}^{K\times D}$ denote the $K$
summary tokens of field $f$ after field-local
attention in block $\ell$.
We collect the summaries from all $F$ fields:
\begin{equation}
\label{eq:cross_summary}
\mathbf{S}_{t}^{(\ell)}
=
\operatorname{Concat}_{f=1}^{F}
\left(\widetilde{\mathbf{S}}_{t,f}^{(\ell)}\right)
\in\mathbb{R}^{FK\times D}.
\end{equation}
These summaries exchange information through
cross-field attention under shared visual
and behavioral context:
\begin{equation}
\label{eq:cross_field}
\widehat{\mathbf{S}}_{t}^{(\ell)}
=
\mathcal{A}_{\mathrm{cf}}^{(\ell)}
\left(
\mathbf{S}_{t}^{(\ell)},
[\mathbf{S}_{t}^{(\ell)};
\mathbf{C}_{t}^{\mathrm{raw}}]
\right),
\end{equation}
where $\mathcal{A}_{\mathrm{cf}}^{(\ell)}$
denotes cross-field attention with summary
queries and summary-plus-condition keys
and values.
The resulting summaries
$\widehat{\mathbf{S}}_{t}^{(\ell)}
\in\mathbb{R}^{FK\times D}$
integrate predictive context across
distributed neural populations under
shared external conditions.

We redistribute the updated summaries
to their respective fields and inject
the shared context into local patch tokens:
\begin{equation}
\label{eq:reinjection}
\widehat{\mathbf{H}}_{t,f}^{(\ell)}
=
\mathcal{A}_{\mathrm{inj}}^{(\ell)}
\left(
\widetilde{\mathbf{H}}_{t,f}^{(\ell)},
\widehat{\mathbf{S}}_{t,f}^{(\ell)}
\right),
\end{equation}
where $\widetilde{\mathbf{H}}_{t,f}^{(\ell)}
\in\mathbb{R}^{P\times D}$ represents
the field-local patch features,
$\widehat{\mathbf{S}}_{t,f}^{(\ell)}
\in\mathbb{R}^{K\times D}$ contains
updated summaries for field $f$,
and $\mathcal{A}_{\mathrm{inj}}^{(\ell)}$
denotes cross-attention from neural
patches to updated summaries.
This allows distributed population-level
context to inform field-specific neural
state prediction.  


\vspace{0.5em}
\noindent
\textbf{Future latent prediction.}
After $N$ blocks, a linear prediction
head maps the final neural patch
representations to next-step binary logits:
\begin{equation}
\label{eq:wm_head}
\mathbf{L}_{t+1}
=
\mathbf{W}_{o}
\operatorname{LN}
\left(\mathbf{H}_{t}^{(N)}\right)
+\mathbf{b}_{o},
\end{equation}
where $\mathbf{H}_{t}^{(N)}
\in\mathbb{R}^{F\times P\times D}$
contains the final neural patch features,
$\mathbf{W}_{o}\in\mathbb{R}^{b\times D}$
and $\mathbf{b}_{o}\in\mathbb{R}^{b}$
are learned output parameters, and
$\mathbf{L}_{t+1}
\in\mathbb{R}^{F\times P\times b}$
contains the logits for predicting
the next-step discrete neural latents.


\subsection{Dynamics-Guided Compression Refinement}
\label{sec:refinement}

While predictive compression captures informative
spatiotemporal structure, it does not explicitly
optimize representations for future neural state
transitions. 
We therefore use future latent prediction to
refine the compression encoder itself, allowing
neural dynamics to guide information preservation
under a fixed bit budget.

\noindent
\textbf{Future latent supervision.}
We initialize the online encoder and BSQ module
from Stage~1 and jointly fine-tune them with the
Structured Neural Dynamics Transformer.
Before Stage~2 training, we precompute and store
discrete latents for all calcium frames using
the pretrained Stage~1 compression module
$\mathcal{C}_0$.
These fixed codes
$\mathbf{Q}_{t+1}^{\mathrm{tar}}
=\mathcal{C}_0(\mathbf{X}_{t+1})$
serve as future latent targets.
Given past compressed latents and aligned
visual-behavioral conditions, the model
predicts future binary logits
$\mathbf{L}_{t+1}$, supervised by:
\begin{equation}
\label{eq:future_loss}
\mathcal{L}_{\mathrm{future}}
=
\operatorname{BCE}
\left(
\mathbf{L}_{t+1},
\frac{\mathbf{Q}_{t+1}^{\mathrm{tar}}+1}{2}
\right),
\end{equation}
where $\operatorname{BCE}$ denotes bitwise
binary cross-entropy with logits.
Through the BSQ straight-through estimator,
prediction gradients update
the dynamics Transformer and the
compression module, allowing neural dynamics
to guide information preservation within
the discrete bottleneck.

\noindent
\textbf{Dynamics-guided learning.}
We combine teacher-forced next-step prediction
with differentiable short-rollout training
to account for errors accumulated from
autoregressive predictions.
The Stage~2 objective is:
\begin{equation}
\label{eq:stage2_loss}
\mathcal{L}_{\mathrm{S2}}
=
\mathcal{L}_{\mathrm{TF}}
+
\mathcal{L}_{\mathrm{AR}},
\end{equation}
where $\mathcal{L}_{\mathrm{TF}}$ and
$\mathcal{L}_{\mathrm{AR}}$ denote teacher-forced
and short-rollout future latent prediction losses,
respectively.
Detailed objectives are provided in the
supplementary.
After refinement, we retain only the updated
encoder and BSQ module to extract discrete
latents for downstream evaluation.
\begin{figure}[t]
    \centering
    \includegraphics[width=\columnwidth]{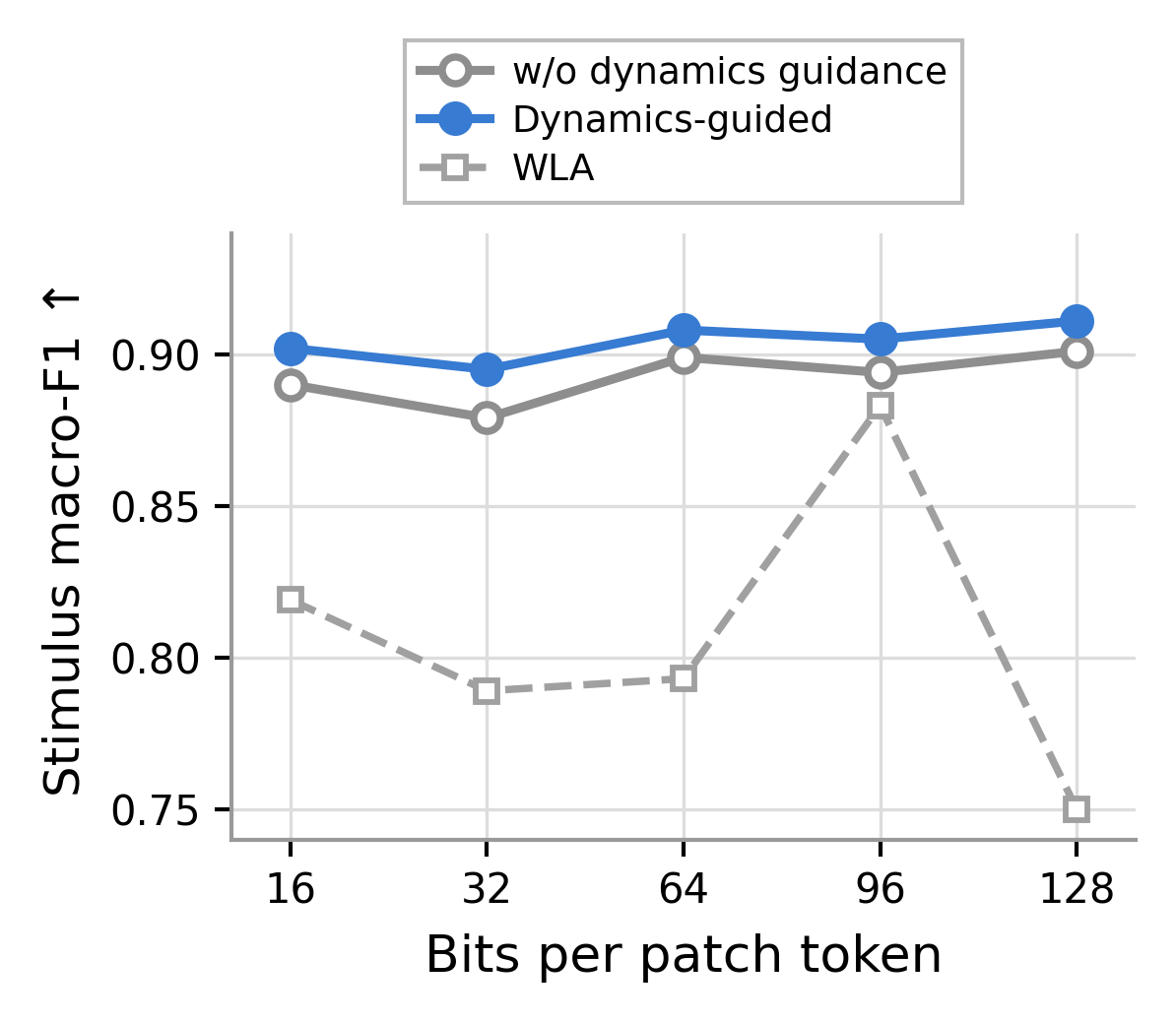}
    \vspace{-20pt}
    \caption{
    \textbf{Stimulus classification across bit budgets.}
    Dynamics-guided refinement consistently
    improves stimulus macro-F1 over the
    initial predictive compression encoder,
    while outperforming WLA at matched
    bit budgets.
    }
    \label{fig:stimulus_bitrate}
    \vspace{-20pt}
\end{figure}

\section{Experiments and Results}
\label{sec:experiments}

\subsection{Experimental Setup}
\label{sec:exp_setup}

\noindent
\textbf{Dataset.}
We evaluate our framework on the MICrONS
functional imaging dataset~\cite{microns2025functional},
which records in vivo neural activity from the
primary and higher visual cortical areas of
an awake mouse during visual stimulation.
We select six simultaneously recorded
two-photon calcium imaging fields in
cortical layer 2/3, spanning three depths
(150--170 $\mu$m) and two lateral positions
separated by approximately 580 $\mu$m.
Each field contains 50,000 fluorescence
frames at a resolution of $248\times440$,
sampled at 8.61 Hz, with over 1,000
segmented neuronal regions of interest.
The recordings include naturalistic and
parametric visual stimuli, pupil measurements,
and locomotion.
All modalities are temporally aligned
using their acquisition timestamps.
We use chronologically separated data
splits to prevent temporal leakage.

\vspace{0.5em}
\noindent
\textbf{Baselines and implementation.}
We compare predictive discrete compression
against reconstruction-based
VQ-VAE~\cite{vanDenOord2017vqvae},
VQGAN~\cite{esser2021vqgan}, 
VAEFormer~\cite{aeolus2025vaeformer}, and
WLA~\cite{zhao2026wla}. 
All methods are evaluated using their
available compression configurations,
with matched-rate comparisons where possible.
To isolate the effect of dynamics-guided
refinement, we further compare the
Stage~1 predictive compression encoder
with its Stage~2 refined counterpart
under identical bit budgets.
Our primary configuration employs a
ViT-Tiny encoder with a 64-bit
BSQ bottleneck.
Stage~2 initializes the compression module
from Stage~1 and jointly optimizes the
encoder, BSQ module, and Structured Neural
Dynamics Transformer.
The dynamics model uses $F=6$ imaging fields,
$P=448$ patches per field,
$K=4$ summary tokens per field,
and a hidden dimension of $D=192$.
Given 16 observed frames, we train with
teacher-forced prediction and differentiable
short rollouts, and evaluate forecasting
over horizons of up to 32 steps.
Additional training details are provided
in the supplementary material.


\vspace{0.5em}
\noindent
\textbf{Evaluation metrics.}
We report bits per pixel (BPP) and
compression ratio (CR) to assess
compression efficiency.
Representation quality is assessed using
linear probes for pupil and running decoding
($R^2$), visual stimulus classification
(macro-F1), and neural population activity
decoding ($R^2$).
For behavioral and stimulus readouts,
we jointly use representations from all
imaging fields, while population activity
is decoded from the joint-field representation
to the target neural population.
We compare pretrained and refined
representations using identical 
evaluation protocols.  

\subsection{Predictive Neural Compression}
\label{sec:exp_stage1}

We assess the neural utility of compressed
representations through three complementary
downstream tasks.
\textit{Behavior decoding} predicts pupil
size and running velocity from neural
latents using ridge regression.
\textit{Stimulus classification} identifies
three visual stimulus categories
(Clip, Monet2, and Trippy) using
multinomial logistic regression.
\textit{Population activity decoding}
uses ridge regression to predict the
fraction of active neurons across all
fields over the next 17 frames, given
compressed neural latents from the
preceding 26 frames.
Performance is measured by $R^2$
averaged across the 17 future steps.
These tasks probe complementary behavioral,
sensory, and population-level information
retained after compression.
For all three tasks, we use representations
from all six imaging fields.
All readouts are trained independently
using temporally blocked cross-validation.

Table~\ref{tab:compression} compares our
method with reconstruction-based compression
baselines across compression ratios of
32--409.6$\times$.
Even without dynamics-guided refinement,
our Stage~1 representations demonstrate
strong performance across downstream tasks.
At 64 bits per patch ($64\times$
compression), Stage~1 achieves pupil
decoding $R^2=0.549$, stimulus
macro-F1 of 0.899, and population
activity decoding $R^2=0.631$.
Compared with WLA at the same bitrate,
these results improve upon 0.465, 0.793,
and 0.601, respectively.
Similar advantages are observed at
16 and 128 bits per patch.
These findings demonstrate that
observation-grounded predictive learning
provides an effective foundation for
learning informative discrete neural
representations under high compression,
without explicitly modeling future
population evolution.


\begin{figure}[t]
    \centering
    \includegraphics[width=\columnwidth]{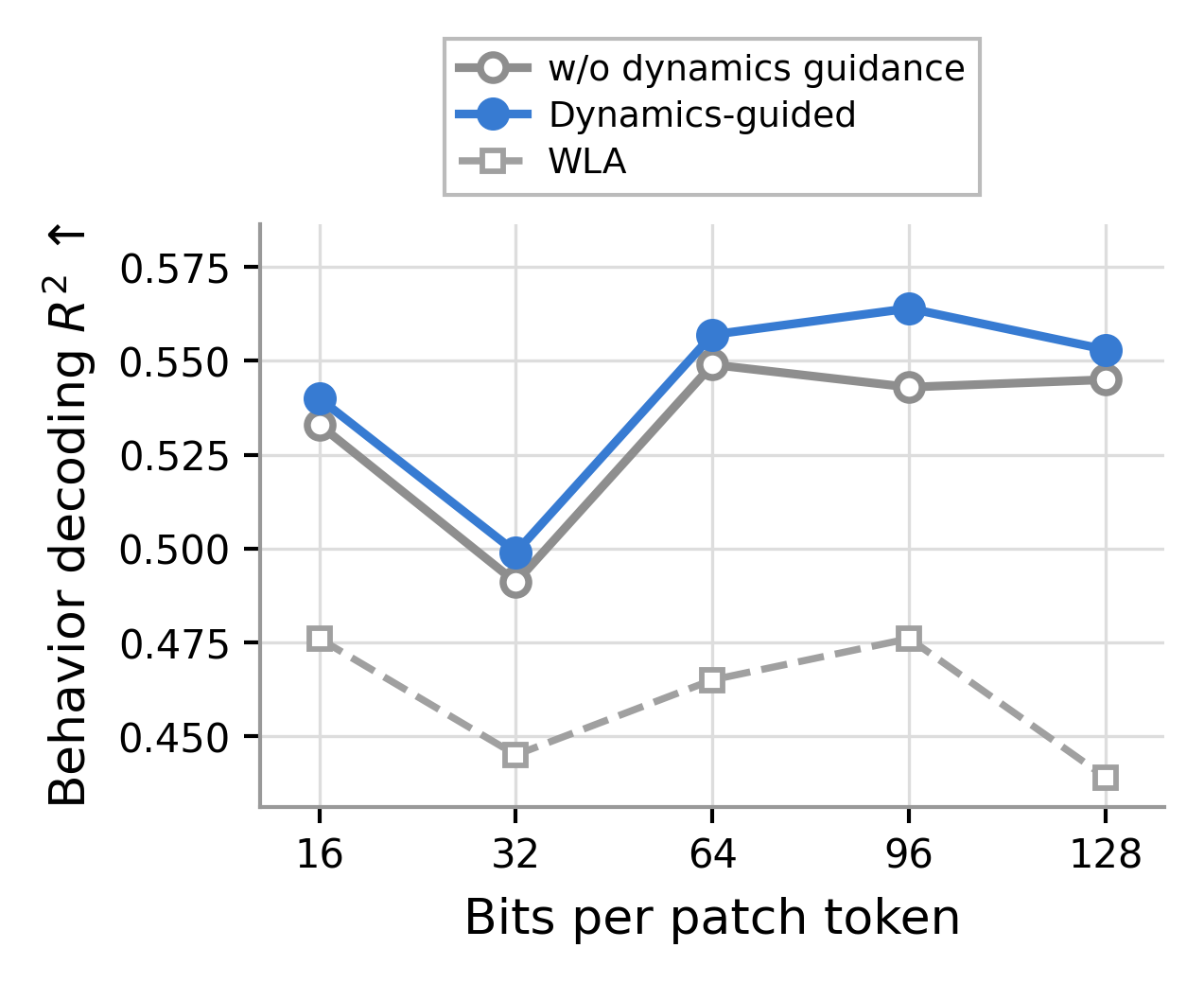}
    \vspace{-20pt}
    \caption{
    \textbf{Behavior decoding across bit budgets.}
    Dynamics-guided refinement consistently
    improves pupil decoding $R^2$ over
    the initial encoder across all five
    evaluated bit budgets.
    }
    \label{fig:behavior_bitrate}
    \vspace{-10pt}
\end{figure}


\begin{figure}[t]
    \centering
    \includegraphics[width=\columnwidth]{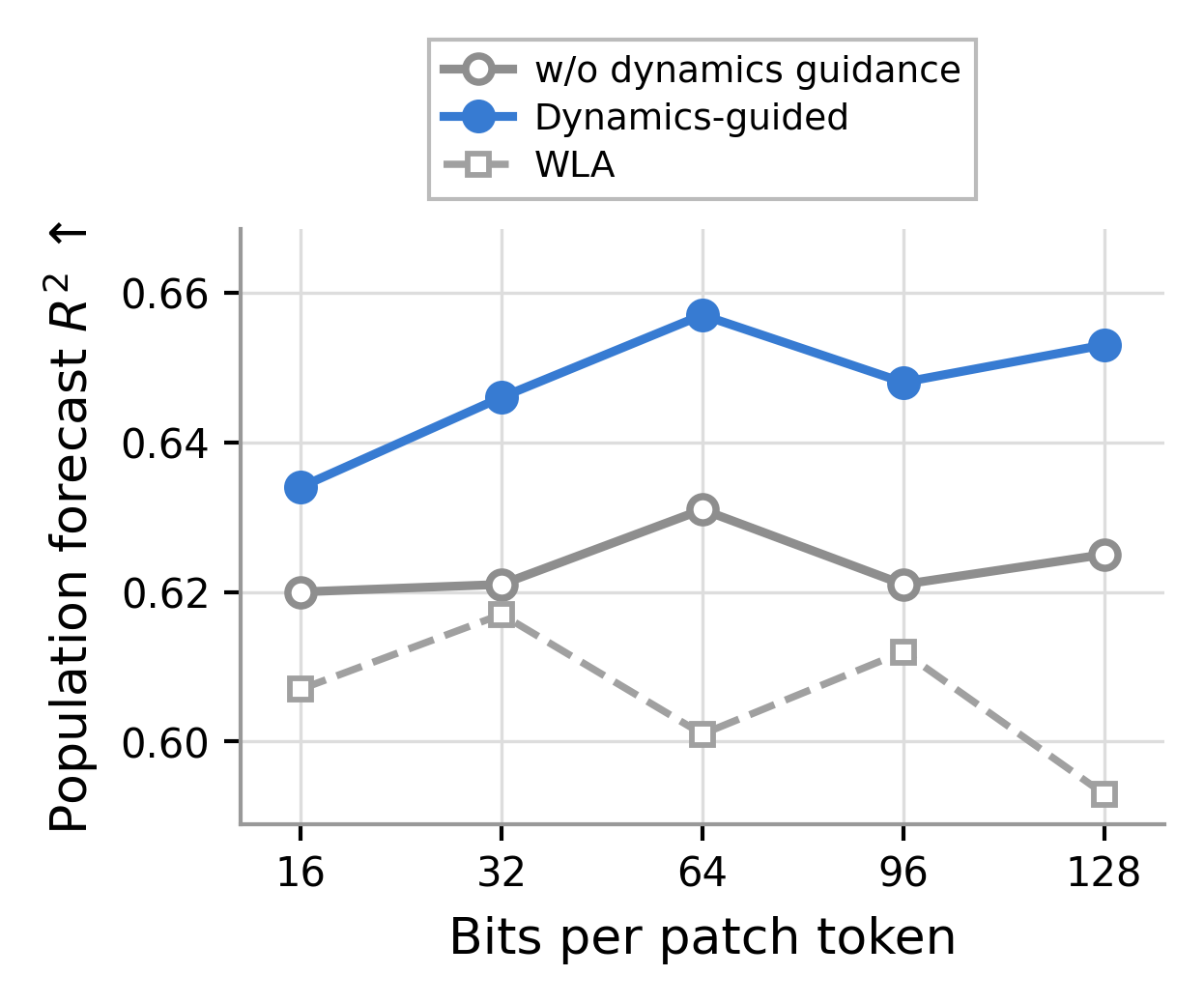}
    \vspace{-20pt}
    \caption{
    \textbf{Population activity decoding across
    bit budgets.}
    Dynamics-guided representations consistently
    improve future population activity decoding
    over the initial encoder and WLA,
    with the highest $R^2$ achieved at 64 bits.
    }
    \label{fig:population_bitrate}
    \vspace{-20pt}
\end{figure}


\subsection{Dynamics-Guided Compression Refinement}
\label{sec:exp_refinement}

We next investigate whether learning
conditional neural population dynamics
can further improve the information preserved
by compressed representations.
To isolate the contribution of dynamics
guidance, we compare the refined Stage~2
encoder against its Stage~1 counterpart
at identical bit budgets.
As shown in Table~\ref{tab:compression},
dynamics-guided refinement consistently
improves all four downstream metrics
across the three reported bit budgets.
For pupil decoding, Stage~2 increases
$R^2$ by 0.007--0.008 over Stage~1.
Stimulus classification improves by
0.009--0.012 in macro-F1, while future
population activity decoding gains
0.014--0.028 in $R^2$.
Running velocity decoding also improves
across all three bitrates, although
the resulting $R^2$ values remain negative.
At 64 bits per patch ($64\times$ compression),
our refined representations achieve
pupil decoding $R^2=0.557$,
stimulus macro-F1 of 0.908,
and population activity decoding
$R^2=0.657$, compared with
0.549, 0.899, and 0.631 before
refinement.
Figures~\ref{fig:stimulus_bitrate}--
\ref{fig:population_bitrate}
further shows that these improvements
extend across five bit budgets,
with consistent gains in behavioral,
stimulus, and population-level readouts.
Importantly, these gains are obtained
without increasing the compressed
bit budget.
This suggests that conditional
future-state prediction provides
a complementary learning signal
for refining the information retained
by the compression encoder, beyond
the observation-grounded predictive
objective of Stage~1.

\begin{table}[t]
\centering
\small
\renewcommand{\arraystretch}{1.3}
\setlength{\tabcolsep}{5pt}

\caption{
\textbf{Cross-session representation transfer
of DyNeCo (64-bit).}
DyNeCo is evaluated
on an unseen recording session without
fine-tuning. 
All scores are multiplied by $100$.
}
\label{tab:cross_session}

\begin{tabular}{lcc}
\toprule
\textbf{Readout} &
\textbf{Training Session} &
\textbf{Unseen Session} \\
\midrule

Pupil $R^2$ $\uparrow$
& 55.7 & 38.0 \\

Running $R^2$ $\uparrow$
& -6.7 & -10.3 \\

Frame macro-F1 $\uparrow$
& 90.8 & 75.9 \\

Population $R^2$ $\uparrow$
& 65.7 & 56.5 \\

\bottomrule
\end{tabular}
\vspace{-9pt}
\end{table}

\subsection{Analysis of Dynamics-Guided Learning}
\label{sec:exp_analysis}

\begin{figure}[t]
    \centering
    \includegraphics[width=\columnwidth]{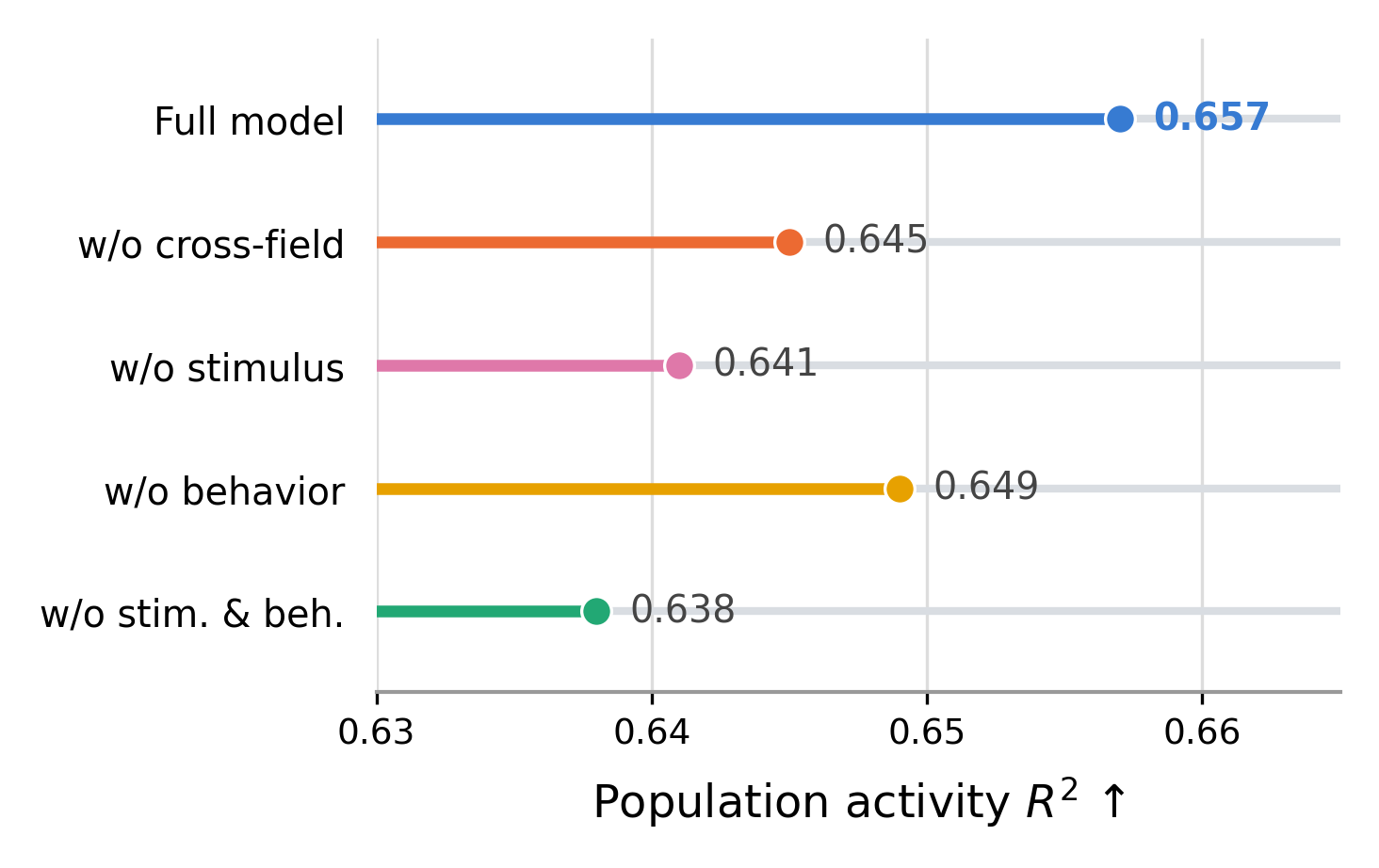}
    \vspace{-20pt}
    \caption{
    \textbf{Ablation of structured neural dynamics
    modeling at 64 bits per patch.}
    Downstream population activity decoding
    $R^2$ for the full model and variants
    without cross-field attention, visual
    conditioning, or behavioral conditioning.
    }
    \label{fig:dynamics_ablation}
    \vspace{-15pt}
\end{figure}

\noindent
\textbf{Cross-field communication and external conditioning.}
We investigate the contributions of
cross-field communication and external
conditioning through 64-bit ablations.
As shown in Fig.~\ref{fig:dynamics_ablation},
removing summary-based cross-field attention
reduces population activity decoding
$R^2$ from 0.657 to 0.645.
Without cross-field communication,
the model cannot directly integrate
information from other imaging fields,
suggesting that exchanging compact
field summaries provides
distributed predictive context.
This mechanism allows field-specific
representations to incorporate information
from other populations without directly
exchanging all neural patch tokens.
Removing visual or behavioral conditioning
reduces $R^2$ to 0.641 and 0.649,
respectively, while removing both
further decreases it to 0.638.
The larger impact of visual conditioning
suggests that stimulus information provides
useful context for these
visually driven neural populations,
while behavioral signals may capture
additional activity variations.
Together, these results support the
contributions of distributed neural
context and external conditions to
compressed representation quality.

\vspace{0.5em}
\noindent
\textbf{Cross-session representation transfer.}
We further investigate whether the
compressed representations remain useful
beyond the training recording.
Using the 64-bit DyNeCo, we evaluate
an unseen MICrONS session with different
imaging depths, temporal sampling rates,
and fluorescence statistics, as described
in Sec.~\ref{sec:exp_setup}.
The compression encoder is transferred
without fine-tuning, while downstream
linear probes are trained separately
on the new session.
As shown in Table~\ref{tab:cross_session},
population activity decoding achieves
$R^2=0.565$, compared with 0.657
on the training session.
Pupil decoding and stimulus classification
reach $R^2=0.380$ and macro-F1 of 0.759,
respectively, while running decoding
remains challenging ($R^2=-0.103$).
Notably, population activity decoding
exhibits a smaller performance decrease
than the pupil and stimulus readouts.
This suggests that the learned compressed
representations retain useful
population-level information despite
substantial recording differences
across imaging conditions and populations.
However, the observed variations may
also reflect changes in task difficulty
and temporal sampling across sessions.
Overall, these results provide initial
evidence of cross-session transferability
without encoder adaptation, rather than
establishing session-invariant representations.

\section{Discussion and Conclusion}
\label{sec:conclusion}



We presented a two-stage framework for
high-ratio neural compression that combines
predictive discrete learning with
dynamics-guided encoder refinement.
Experiments on MICrONS demonstrate that
learning conditional neural population
dynamics improves downstream representation
quality across multiple bit budgets
without increasing the compression rate.
While predictive accuracy alone does not
necessarily capture all information
relevant to downstream neural analyses,
future-state supervision provides a
complementary signal for determining
what information is preserved.
Our findings highlight the potential
of moving beyond observation-level
information preservation toward compression
guided by neural population evolution.
Future work could explore adaptive
compression objectives that account for
different temporal scales and functional
dependencies across distributed neural populations.

{
    \small
    \bibliographystyle{ieeenat_fullname}
    \bibliography{main}
}

\clearpage
\setcounter{page}{1}
\maketitlesupplementary


\noindent
This supplementary material provides additional
technical details and extended experimental results
supporting the main paper.
Specifically, we include:
(i) dataset descriptions and preprocessing procedures,
presented in Section~\ref{sec:sup_dataset};
(ii) implementation details of the two-stage compression
framework, described in Section~\ref{sec:sup_implementation};
(iii) definitions of the training objectives,
provided in Section~\ref{sec:sup_objectives};
(iv) downstream evaluation protocols,
detailed in Section~\ref{sec:sup_downstream};
(v) evaluation metric definitions,
presented in Section~\ref{sec:sup_metrics};
(vi) full quantitative results,
reported in Section~\ref{sec:sup_results};
(vii) extended cross-session transfer experiments,
presented in Section~\ref{sec:sup_transfer};
(viii) additional ablation studies,
provided in Section~\ref{sec:sup_ablation}. 
and (ix) cross-field dependency analysis,
discussed in Section~\ref{sec:sup_crossfield}.

\section{Dataset and Preprocessing}
\label{sec:sup_dataset}

\noindent\textbf{Dataset.}
We use the MICrONS functional imaging
dataset, consisting of in vivo two-photon
calcium imaging recordings from the
mouse visual cortex.
The main experiments use
six simultaneously recorded imaging fields
from session 9, 
spanning two lateral positions and three depths
(150, 160, and 170~$\mu$m).
The anatomically registered fields
primarily cover primary visual cortex
(V1), with additional contributions from
rostrolateral (RL) and smaller portions
of anterolateral (AL) and lateromedial
(LM) visual areas.
Each field contains 50,000 frames at
$248\times440$ resolution, sampled at
8.61~Hz, with 8,415 
segmented neuronal regions of interest 
across the selected fields.
For cross-session evaluation, we use data from 
session 7. 
This recording contains 40,000 frames
at approximately 6.30~Hz, with six
selected fields spanning depths of
130, 200, and 340~$\mu$m and 9,771
segmented neurons.
Both sessions exhibit similar anatomical
coverage in registered fields but differ
in imaging locations, depths, recording times,
temporal sampling rates, and fluorescence statistics,
while sharing stimulus categories and
behavioral measurements.
These differences introduce recording
shifts that allow us to examine the
transferability of compressed neural
representations beyond the training session under varying conditions.

\noindent\textbf{Preprocessing.}
Frames are reflect-padded from
$248\times440$ to $256\times448$ and
divided into non-overlapping
$16\times16$ patches, yielding
448 spatial tokens per frame.
Fluorescence values are standardized
using a single mean and standard
deviation shared across all six fields.
Behavioral signals are aligned
to calcium acquisition timestamps
through linear interpolation.
We use chronological 80/10/10 splits
for representation learning, with
separation gaps of at least 258 frames
to reduce temporal leakage.

\section{Additional Implementation Details}
\label{sec:sup_implementation}

\noindent\textbf{Stage 1: Predictive Discrete Compression.}
We adopt a frame-causal ViT-Tiny encoder
with 12 Transformer blocks, hidden
dimension 192, and three attention heads.
The encoder processes 16-frame clips
and aggregates features from four
intermediate layers before BSQ.
The BSQ module is inserted between the
online encoder and the predictor, 
mapping the resulting
768-dimensional features to binary
codes of $b$ bits.
Given encoder features, BSQ first projects
them into a lower-dimensional space,
normalizes the projected features,
and applies sign quantization to obtain
binary representations.
The resulting discrete codes are then projected
back into the predictor feature space.
A straight-through estimator enables
gradient propagation through the
quantization operation.
We train using AdamW with a peak
learning rate of $2\times10^{-4}$,
and weight decay of 0.04. 
The target encoder is updated
using exponential moving averaging (EMA) 
with momentum 0.999.
We evaluate bit budgets of
$b\in\{16,32,64,96,128\}$. 
The 64-bit configuration serves as 
the primary setting for our experiments. 

\noindent\textbf{Stage 2: Structured Neural Dynamics.}
The Structured Neural
Dynamics Transformer consists
of six blocks with hidden dimension
192 and four attention heads.
Each field contains 448 neural patch
tokens and four learnable summary
tokens.
Field-local spatial and causal
temporal attention are combined
with summary-based cross-field
communication and visual-behavioral
conditioning.
Visual inputs are represented using
frozen DINOv3, while
behavioral measurements are embedded
through an MLP.
The compression module is
initialized from Stage 1 and jointly
optimized with a dynamics Transformer.
Training uses AdamW with learning
rates of $10^{-5}$ and
$3\times10^{-4}$ for the compression module
and dynamics model, respectively.
The compression module is frozen for the first
500 iterations, followed by joint
optimization.
After training, the refined
compression module are used
for downstream evaluation.

\begin{table*}[t]
\centering
\small
\renewcommand{\arraystretch}{1.15}
\setlength{\tabcolsep}{4pt}

\newcommand{\supbestscore}[1]{%
  \textcolor{red!70!black}{\textbf{#1}}}
\newcommand{\supsecondscore}[1]{%
  \textcolor{blue!70!black}{\textbf{#1}}}

\caption{
\textbf{Full quantitative comparison of neural
compression and downstream representation
evaluation on MICrONS.}
DyNeCo$^\dagger$ denotes the variant without
dynamics-guided refinement.
All downstream scores are multiplied by
$100$ for readability.
Best and second-best results are highlighted in
\textcolor{red!70!black}{\textbf{red}} and
\textcolor{blue!70!black}{\textbf{blue}},
respectively.
}
\label{tab:sup_full_compression}

\begin{tabular*}{\textwidth}{
@{\extracolsep{\fill}}lccccccc}
\toprule
\textbf{Method} &
\textbf{Bit} &
\textbf{BPP}$\downarrow$ &
\textbf{CR}$\uparrow$ &
\textbf{Pupil $R^2$}$\uparrow$ &
\textbf{Running $R^2$}$\uparrow$ &
\textbf{Frame macro-F1}$\uparrow$ &
\textbf{Population $R^2$}$\uparrow$ \\
\midrule

VQGAN~\cite{esser2021vqgan}
& -- & .0391 & $\times409.6$
& 50.2 & -11.0 & 88.6 & 61.5 \\

VQ-VAE~\cite{vanDenOord2017vqvae}
& -- & .0391 & $\times409.6$
& 49.5 & \supbestscore{-3.2}
& 87.6 & 60.0 \\

VAEFormer$^{}$~\cite{aeolus2025vaeformer}
& -- & .250 & $\times64$
& 53.8 & -5.8 & 89.9 & 56.8 \\

\midrule

\multirow{5}{*}{WLA~\cite{zhao2026wla}}
& 16 & .0625 & $\times256$
& 47.6 & -22.9 & 81.9 & 60.7 \\

& 32 & .125 & $\times128$
& 44.5 & -25.9 & 78.9 & 61.7 \\

& 64 & .250 & $\times64$
& 46.5 & -13.5 & 79.3 & 60.1 \\

& 96 & .375 & $\times42.7$
& 47.6 & -5.0 & 88.3 & 61.2 \\

& 128 & .500 & $\times32$
& 43.9 & -21.0 & 75.0 & 59.3 \\

\midrule

\multirow{5}{*}{DyNeCo$^\dagger$}
& 16 & .0625 & $\times256$
& 53.3 & \supsecondscore{-3.6}
& 89.0 & 62.0 \\

& 32 & .125 & $\times128$
& 49.1 & -5.3 & 87.9 & 62.1 \\

& 64 & .250 & $\times64$
& 54.9 & -7.5 & 89.9 & 63.1 \\

& 96 & .375 & $\times42.7$
& 54.3 & -8.9 & 89.4 & 62.1 \\

& 128 & .500 & $\times32$
& 54.5 & -9.0 & 90.1 & 62.5 \\

\midrule

\multirow{5}{*}{DyNeCo}
& 16 & .0625 & $\times256$
& 54.0 & \supbestscore{-3.2}
& 90.2 & 63.4 \\

& 32 & .125 & $\times128$
& 49.9 & -4.3 & 89.5 & 64.6 \\

& 64 & .250 & $\times64$
& \supsecondscore{55.7} & -6.7
& \supsecondscore{90.8}
& \supbestscore{65.7} \\

& 96 & .375 & $\times42.7$
& \supbestscore{56.4} & -6.8
& 90.5 & 64.8 \\

& 128 & .500 & $\times32$
& 55.3 & -7.4
& \supbestscore{91.1}
& \supsecondscore{65.3} \\

\bottomrule
\end{tabular*}
\end{table*}


\section{Additional Training Objective Details}
\label{sec:sup_objectives}

\noindent\textbf{Stage 1 Objective.}
Predictive discrete compression is trained
with masked feature prediction,
distance-weighted context supervision,
and BSQ regularization:

\begin{equation}
\mathcal{L}_{S1}
=
\mathcal{L}_{\mathrm{mask}}
+
\lambda_{\mathrm{ctx}}
\mathcal{L}_{\mathrm{ctx}}
+
\mathcal{L}_{\mathrm{BSQ}}.
\end{equation}

Both predictive terms use the
$\ell_1$ distance between predictor
outputs and stop-gradient EMA targets.
The context loss additionally weights
each token by $d^{-1/2}$, where $d$
denotes its distance to the nearest
masked token.
The coefficient $\lambda_{\mathrm{ctx}}$
is warmed up to 0.5.
To encourage effective utilization of the
discrete bottleneck, we adopt an
entropy-based BSQ regularizer:

\begin{equation}
\mathcal{L}_{\mathrm{BSQ}}
=
\zeta
\left(
\mathcal{H}_{\mathrm{sample}}
-
\mathcal{H}_{\mathrm{codebook}}
\right),
\end{equation}
where $\zeta=0.1$ controls the
regularization strength.
$\mathcal{H}_{\mathrm{sample}}$ denotes
the average entropy of individual binary
codes, encouraging confident bit assignments,
while $\mathcal{H}_{\mathrm{codebook}}$
measures the entropy of the aggregated
bit distribution across samples,
encouraging balanced utilization of
the binary code space.
Together, these terms promote
informative and diverse discrete
representations.

\noindent\textbf{Stage 2 Objective.}
Stage 2 uses future latent
targets generated by the pretrained
Stage 1 compression module.
Let $\mathbf{q}_{t}$ denote a target
binary code and $\boldsymbol{\ell}_{t}$
the corresponding prediction logits.
The bitwise prediction loss is: 

\begin{equation}
\mathcal{B}(\boldsymbol{\ell}_t,\mathbf{q}_t)
=
\operatorname{BCEWithLogits}
\left(
\boldsymbol{\ell}_t,
\frac{\mathbf{q}_t+1}{2}
\right).
\end{equation}

Teacher-forced supervision averages
next-step prediction errors over the
16-step training window:

\begin{equation}
\mathcal{L}_{\mathrm{TF}}
=
\frac{1}{16}
\sum_{k=1}^{16}
\mathcal{B}
(\boldsymbol{\ell}_{t+k},
\mathbf{q}_{t+k}).
\end{equation}

For autoregressive supervision,
we replace the final observed
input latent with the differentiable
soft-bit prediction from the
preceding step:

\begin{equation}
\widetilde{\mathbf{q}}_{t+15}
=
\tanh\left(
\frac{\boldsymbol{\ell}_{t+15}}{2}
\right).
\end{equation}

The modified sequence is passed
through the dynamics model again,
producing
$\boldsymbol{\ell}_{t+16}^{\mathrm{AR}}$.
The autoregressive objective is: 

\begin{equation}
\mathcal{L}_{\mathrm{AR}}
=
\frac{1}{2}
\left[
\mathcal{B}
(\boldsymbol{\ell}_{t+15},
\mathbf{q}_{t+15})
+
\mathcal{B}
(\boldsymbol{\ell}_{t+16}^{\mathrm{AR}},
\mathbf{q}_{t+16})
\right].
\end{equation}

The resulting training objective is: 

\begin{equation}
\mathcal{L}_{S2}
=
\mathcal{L}_{\mathrm{TF}}
+
\mathcal{L}_{\mathrm{AR}}
+
\mathcal{L}_{\mathrm{BSQ}}.
\end{equation}

The BSQ regularization term is
activated after the encoder is
unfrozen at iteration 500.
Gradients propagate through the
soft feedback without detachment,
allowing future-state prediction
to refine the compression module.

\begin{table*}[t]
\centering
\small
\renewcommand{\arraystretch}{1.2}
\setlength{\tabcolsep}{4pt}

\newcommand{\transferbest}[1]{%
  \textcolor{red!70!black}{\textbf{#1}}}
\newcommand{\transfersecond}[1]{%
  \textcolor{blue!70!black}{\textbf{#1}}}

\caption{
\textbf{Cross-session representation transfer
on MICrONS.}
Each entry reports the training-session
$\rightarrow$ unseen-session score.
All downstream scores are multiplied
by $100$ for readability.
Best and second-best unseen-session
results are highlighted in
\textcolor{red!70!black}{\textbf{red}}
and \textcolor{blue!70!black}{\textbf{blue}},
respectively.
}
\label{tab:sup_cross_session}

\begin{tabular*}{\textwidth}{
@{\extracolsep{\fill}}lccccc}
\toprule
\textbf{Method} &
\textbf{Bit} &
\textbf{Pupil $R^2$}$\uparrow$ &
\textbf{Running $R^2$}$\uparrow$ &
\textbf{Frame macro-F1}$\uparrow$ &
\textbf{Population $R^2$}$\uparrow$ \\
\midrule

VQGAN~\cite{esser2021vqgan}
& --
& 50.2 $\rightarrow$ 28.5
& -11.0 $\rightarrow$ -12.1
& 88.6 $\rightarrow$ 74.3
& 61.5 $\rightarrow$ 49.9 \\

VQ-VAE~\cite{vanDenOord2017vqvae}
& --
& 49.5 $\rightarrow$ 34.3
& -3.2 $\rightarrow$ -18.6
& 87.6 $\rightarrow$ 74.4
& 60.0 $\rightarrow$ 45.8 \\

VAEFormer~\cite{aeolus2025vaeformer}
& --
& 53.8 $\rightarrow$ 35.1
& -5.8 $\rightarrow$ -11.8
& 89.9 $\rightarrow$ 72.0
& 56.8 $\rightarrow$ 43.6 \\

\midrule

\multirow{3}{*}{WLA~\cite{zhao2026wla}}
& 16
& 47.6 $\rightarrow$ 30.1
& -22.9 $\rightarrow$ \transfersecond{-8.0}
& 81.9 $\rightarrow$ 70.4
& 60.7 $\rightarrow$ 50.4 \\

& 64
& 46.5 $\rightarrow$ 29.1
& -13.5 $\rightarrow$ -12.7
& 79.3 $\rightarrow$ 69.8
& 60.1 $\rightarrow$ 49.8 \\

& 128
& 43.9 $\rightarrow$ 24.7
& -21.0 $\rightarrow$ -20.2
& 75.0 $\rightarrow$ 70.1
& 59.3 $\rightarrow$ 48.4 \\

\midrule

\multirow{3}{*}{DyNeCo}
& 16
& 54.0 $\rightarrow$ 36.1
& -3.2 $\rightarrow$ \transferbest{-7.6}
& 90.2 $\rightarrow$ 75.4
& 63.4 $\rightarrow$ 54.2 \\

& 64
& 55.7 $\rightarrow$ \transferbest{38.0}
& -6.7 $\rightarrow$ -10.3
& 90.8 $\rightarrow$ \transfersecond{75.9}
& 65.7 $\rightarrow$ \transferbest{56.5} \\

& 128
& 55.3 $\rightarrow$ \transfersecond{37.2}
& -7.4 $\rightarrow$ -11.6
& 91.1 $\rightarrow$ \transferbest{76.4}
& 65.3 $\rightarrow$ \transfersecond{56.4} \\

\bottomrule
\end{tabular*}
\end{table*}

\section{Downstream Evaluation Protocols}
\label{sec:sup_downstream}

We evaluate compressed representations
using three downstream tasks:
behavior decoding, visual stimulus
classification, and neural population
activity decoding.
All evaluations use compressed latents
extracted by the compression module. 
The latent codes from six imaging fields are
concatenated to form
the input features for each downstream probe.
All downstream results use temporally
blocked cross-validation to account
for temporal dependencies. 


\noindent\textbf{Behavior Decoding.}
Ridge regression is used to predict
pupil measurements and running velocity.
Pupil performance is reported as
the mean $R^2$ across pupil area,
major axis, and minor axis.
Running performance is evaluated
using signed log-transformed velocity.
Both are decoded at the same
time step as the input latents.

\noindent\textbf{Stimulus Classification.}
We evaluate stimulus information
by three visual stimulus categories:
Clip, Monet2, and Trippy.
A multinomial logistic regression
classifier is trained on compressed
neural representations.
Classification performance is
measured by frame-level macro-F1.

\noindent\textbf{Population Activity Decoding.}
We predict the fraction of active neurons
across all six fields from the
preceding 26 frames of compressed
representations.
A neuron is considered active when
its fluorescence exceeds 2.5 standard
deviations above its training mean.
Ridge regression predicts population
activity over the following 17 frames,
and $R^2$ is averaged across horizons.

\section{Evaluation Metric Definitions}
\label{sec:sup_metrics}

\noindent\textbf{Compression Metrics.}
We evaluate compression efficiency using
bits per pixel (BPP) and compression ratio (CR).
For $b$ binary bits per $16\times16$ patch,
we compute

\begin{equation}
\mathrm{BPP}=\frac{b}{256},
\qquad
\mathrm{CR}=\frac{16\times256}{b}
=\frac{4096}{b}.
\end{equation}

Here, 256 is the number of pixels per patch,
and 16 denotes the bit depth of the original
fluorescence data.
Both metrics use the padded image dimensions
and exclude metadata and entropy coding overhead.
Lower BPP and higher CR indicate stronger compression.

\noindent\textbf{Behavior and Population Decoding.}
We use the coefficient of
determination ($R^2$) to evaluate
behavioral and population activity
decoding:

\begin{equation}
R^2 =
1-
\frac{\sum_{i=1}^{N}(y_i-\hat{y}_i)^2}
{\sum_{i=1}^{N}(y_i-\bar{y})^2},
\end{equation}
where $N$ is the number of samples,
$y_i$ and $\hat{y}_i$ denote the ground-truth
and predicted values, and $\bar{y}$ is the
mean ground-truth value.
Higher $R^2$ indicates better prediction,
while negative values indicate performance
below the constant-mean baseline.
For population decoding, $R^2$ is averaged
over 17 future prediction steps.

\noindent\textbf{Stimulus Classification.}
We use frame-level macro-F1 to evaluate
classification across three stimulus categories:

\begin{equation}
\mathrm{Macro\mbox{-}F1}
=
\frac{1}{3}\sum_{c=1}^{3}
\frac{2P_cR_c}{P_c+R_c},
\end{equation}
where $P_c$ and $R_c$ denote precision
and recall for category $c$, respectively.
Macro-F1 weights all categories equally,
with higher values indicating better performance.





\begin{figure*}[t]
\centering
\includegraphics[width=\textwidth]{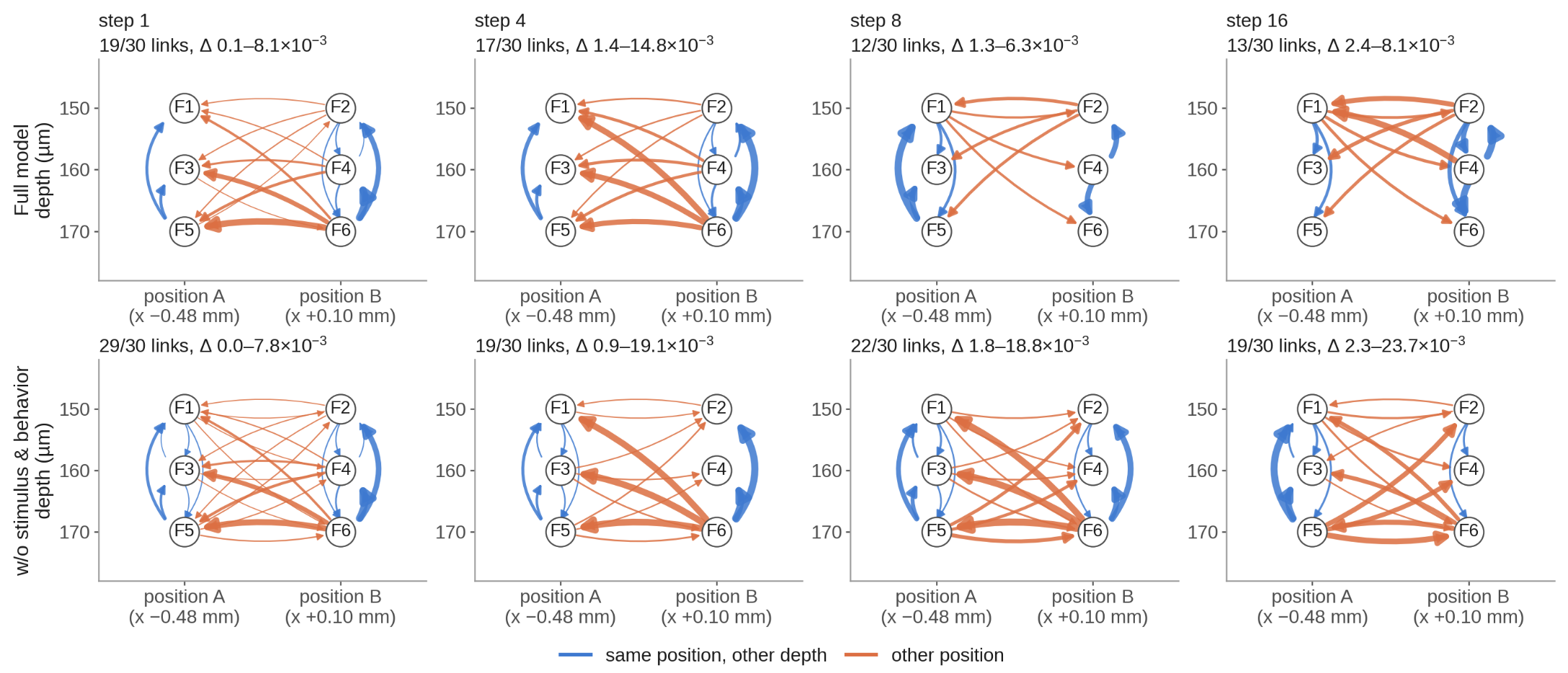}
\caption{
\textbf{Spatial and temporal structure of
cross-field predictive dependencies.}
Directed arrows indicate source-to-target
field contributions to future latent
prediction, measured by the increase
in target-field BCE when the source
field is removed.
Blue and orange arrows represent
within-position and cross-position
dependencies, respectively.
Arrow widths are normalized separately
within each panel.
Columns correspond to prediction
horizons of 1, 4, 8, and 16 steps;
rows compare models with and without
visual-behavioral conditioning.
}
\label{fig:sup_crossfield}
\end{figure*}


\section{Full Quantitative Results}
\label{sec:sup_results}

Due to space limitations, the main paper
tabulates results at selected bit budgets.
Table~\ref{tab:sup_full_compression} provides the
complete quantitative results across all evaluated
compression rates.
In addition to the 16-, 64-, and 128-bit settings
reported in the main table, we include results
at 32 and 96 bits.
DyNeCo consistently improves all four downstream
metrics over its variant without dynamics-guided
refinement across the five evaluated bit budgets,
demonstrating the benefits of dynamics-guided
representation learning.


\section{Cross-session Representation Transfer}
\label{sec:sup_transfer}

We extend the cross-session evaluation
in the main paper to additional compression
baselines and bit budgets.
Table~\ref{tab:sup_cross_session} reports
the complete results on the training
and unseen recording sessions.
All compression encoders are transferred
without adaptation, while downstream
linear probes are trained separately
on each session using identical protocols.
DyNeCo achieves the highest unseen-session
pupil decoding, stimulus classification,
and population activity decoding scores
among the evaluated methods.


\section{Additional Ablation Studies}
\label{sec:sup_ablation} 
Table~\ref{tab:sup_ablation} reports the
complete downstream evaluation results
for the 64-bit ablation variants.
The full model achieves the highest
pupil and population activity decoding
performance under identical compression settings,
while matching the best
stimulus classification result.
These findings further support the
contributions of cross-field communication
and external conditioning to preserving
dynamics-relevant information in
compressed neural representations.

\begin{table}[t]
\centering
\normalsize
\renewcommand{\arraystretch}{1.2}
\setlength{\tabcolsep}{4pt}

\caption{
\textbf{Full downstream evaluation of
64-bit DyNeCo ablations.}
All scores are multiplied by $100$
for readability.
Best results are highlighted in bold.
}
\label{tab:sup_ablation}

\resizebox{\linewidth}{!}{
\begin{tabular}{lccc}
\toprule
\textbf{Variant} &
\textbf{Pupil $R^2$}$\uparrow$ &
\textbf{Frame macro-F1}$\uparrow$ &
\textbf{Population $R^2$}$\uparrow$ \\
\midrule

w/o Cross-field
& 55.5 & 90.5 & 64.5 \\

w/o Stimulus
& 55.6 & 90.3 & 64.1 \\

w/o Behavior
& 55.2 & \textbf{90.8} & 64.9 \\

w/o Stimulus \& Behavior
& 55.1 & 90.3 & 63.8 \\

\midrule

Full DyNeCo
& \textbf{55.7}
& \textbf{90.8}
& \textbf{65.7} \\

\bottomrule
\end{tabular}}
\end{table}












\section{Cross-field Predictive Dependency Analysis}
\label{sec:sup_crossfield}

To further examine the population-level
information captured by the dynamics model,
we analyze directed predictive dependencies
between the six imaging fields.
For each source-target field pair, we
measure the increase in future-state
prediction BCE when the source field
is excluded from the model input.
Positive differences indicate that
the source population provides additional
predictive information about the
target population.
As shown in Fig.~\ref{fig:sup_crossfield},
significant predictive dependencies are
observed both across imaging depths and
between spatially separated recording
positions.
Notably, cross-position dependencies
remain detectable at longer prediction
horizons, suggesting that the model
captures distributed population-level
information beyond local field dynamics.
The dependency patterns also vary with
prediction horizon and external conditioning,
consistent with the possibility that
shared sensory-behavioral context contributes
to cross-population predictability.
These findings provide evidence of
spatially structured predictive relationships
in the learned neural dynamics.
Importantly, such dependencies reflect
model-based predictive contributions
rather than direct anatomical or
causal neural connectivity.

\end{document}